\documentclass{article}
\usepackage{iclr2027_conference,times}

\usepackage{amsmath,amsfonts,bm}

\def\eqref#1{equation~\ref{#1}}

\def\1{\bm{1}}

\DeclareMathAlphabet{\mathsfit}{\encodingdefault}{\sfdefault}{m}{sl}
\SetMathAlphabet{\mathsfit}{bold}{\encodingdefault}{\sfdefault}{bx}{n}

\usepackage{amsmath,amssymb,amsthm}
\usepackage{booktabs}
\usepackage{multirow}
\usepackage{graphicx}
\usepackage[table,dvipsnames]{xcolor}
\usepackage{caption}
\usepackage{subcaption}
\usepackage{array}
\usepackage{tabularx}
\usepackage{adjustbox}
\usepackage{pifont}
\usepackage{hyperref}
\hypersetup{colorlinks=true,allcolors=black}
\usepackage{url}
\usepackage{float}
\usepackage{placeins}
\usepackage{needspace}

\newcommand{\thb}{\theta_b}
\newcommand{\thr}{\theta_r}
\newcommand{\thk}{\theta_k}
\newcommand{\thka}{\theta_{k,\alpha}}
\newcommand{\drob}{\Delta_{\mathrm{rob}}}

\newcommand{\RA}{\mathrm{RA}}
\newcommand{\Ds}{\mathcal{D}_s}
\newcommand{\Dk}{\mathcal{D}_k}

\definecolor{phcol}{HTML}{B5B5B5}
\definecolor{slotcol}{HTML}{B34700}
\definecolor{rulecol}{HTML}{444444}
\definecolor{oursrow}{HTML}{E5E5FF}
\newcommand{\up}{$\uparrow$}
\newcommand{\down}{$\downarrow$}
\newcommand{\yes}{\ding{51}}
\newcommand{\no}{\ding{55}}

\newcommand{\seval}[2]{\mbox{#1{\fontsize{4.5}{5.0}\selectfont\textcolor{rulecol}{$\pm$#2}}}}
\newcommand{\sepair}[4]{\mbox{\seval{#1}{#2}\hspace{0.18em}/\hspace{0.18em}\seval{#3}{#4}}}

\newcommand{\slot}[1]{\textnormal{X}}

\newcommand{\grp}[2]{\addlinespace[1pt]\multicolumn{#1}{@{}l}{\itshape\color{rulecol}#2}\\[0pt]}
\newcommand{\bbgrp}[2]{\addlinespace[1pt]\multicolumn{#1}{@{}l}{\bfseries #2}\\[0.5pt]}
\newcommand{\tblrowindent}{\hspace*{0.75em}}

\newcommand{\figph}[3][\linewidth]{%
  \IfFileExists{#2}{\includegraphics[width=#1]{#2}}%
  {{\color{phcol}\fbox{\parbox[c][#3][c]{\dimexpr#1-2\fboxsep-2\fboxrule\relax}{\centering\footnotesize\itshape
   figure pending\\{\scriptsize\path{#2}}}}}}}

\theoremstyle{plain}
\newtheorem*{margincrit}{Margin criterion}

\title{Robustness After Specialization:\\ 
Installing Adversarial Robustness in Speech Foundation Model Descendants}

\author{%
\begin{minipage}{\dimexpr\textwidth-2\tabcolsep\relax}
\vspace*{0.15in}
\centering
\begin{tabular}{@{}c@{\hspace{0.25in}}c@{}}
\begin{minipage}[t]{2.50in}
\centering
{\normalfont\normalsize\bfseries Aref Mousavi$^{1}$}\\[2.7pt]
{\normalfont\normalsize\fontfamily{cmtt}\selectfont\href{mailto:aref.mousavi.ac@gmail.com}{aref.mousavi.ac@gmail.com}}
\end{minipage}
&
\begin{minipage}[t]{2.50in}
\centering
{\normalfont\normalsize\bfseries Raoof Zare Moayedi$^{1}$}\\[2.7pt]
{\normalfont\normalsize\fontfamily{cmtt}\selectfont\href{mailto:raoofmoayedi2000@gmail.com}{raoofmoayedi2000@gmail.com}}
\end{minipage}
\\[0.36in]
\begin{minipage}[t]{2.50in}
\centering
{\normalfont\normalsize\bfseries Amirparsa Safari$^{1}\textsuperscript{*}$}\\[2.7pt]
{\normalfont\normalsize\fontfamily{cmtt}\selectfont\href{mailto:safariamirparsa@gmail.com}{safariamirparsa@gmail.com}}
\end{minipage}
&
\begin{minipage}[t]{2.50in}
\centering
{\normalfont\normalsize\bfseries Kiarash Kiani Feriz$^{1}\textsuperscript{*}$}\\[2.7pt]
{\normalfont\normalsize\fontfamily{cmtt}\selectfont\href{mailto:kiarashkia138@gmail.com}{kiarashkia138@gmail.com}}
\end{minipage}
\\[0.36in]
\begin{minipage}[t]{2.50in}
\centering
{\normalfont\normalsize\bfseries Shahab Sherafat$^{2}\textsuperscript{*}$}\\[2.7pt]
{\normalfont\normalsize\fontfamily{cmtt}\selectfont\href{mailto:shahabsherafat123@gmail.com}{shahabsherafat123@gmail.com}}
\end{minipage}
&
\begin{minipage}[t]{2.50in}
\centering
{\normalfont\normalsize\bfseries Mohammad Sabokrou$^{3,4}$}\\[2.7pt]
{\normalfont\normalsize\fontfamily{cmtt}\selectfont\href{mailto:mohammad.sabokrou@oist.jp}{mohammad.sabokrou@oist.jp}}
\end{minipage}
\\[0.36in]
\multicolumn{2}{c}{%
\begin{minipage}[t]{2.50in}
\centering
{\normalfont\normalsize\bfseries Mohammad Hossein Rohban$^{1}$}\\[2.7pt]
{\normalfont\normalsize\fontfamily{cmtt}\selectfont\href{mailto:rohban@sharif.edu}{rohban@sharif.edu}}
\end{minipage}}
\\
\end{tabular}\\[0.18in]
\makebox[\linewidth][c]{%
{\normalfont\normalsize
\begin{tabular}{c}
$^{1}$ Sharif University of Technology \qquad $^{2}$ University of Tehran \qquad $^{3}$ New Uzbekistan University\\[4pt]
$^{4}$ Okinawa Institute of Science and Technology
\end{tabular}}%
}
\end{minipage}
}

\iclrfinalcopy

\begin{document}

\maketitle

\begingroup
\renewcommand{\thefootnote}{\fnsymbol{footnote}}
\footnotetext[1]{These authors contributed equally.}
\endgroup

\lhead{Accepted at ICLR 2027}

\begin{abstract}
Speech foundation models are often specialized into task-specific descendants before adversarial robustness becomes a deployment requirement. We study \emph{post-hoc robustness installation}: can robustness learned once at a foundation backbone be installed into an already fine-tuned descendant without downstream labels, the original fine-tuning pipeline, per-descendant adversarial training, or additional inference-time computation? From unlabeled source audio, we learn a task-agnostic backbone update $\drob$. It reduces adversarial representation drift while explicitly minimizing clean-representation changes. For each descendant, we add the same update at a fixed, untuned scale. We then freeze the patched encoder and realign its linear readout on clean unlabeled audio. We evaluate three backbones on five speech tasks, producing 15 descendants through full encoder fine-tuning. With one shared update per backbone, seven-attack robust accuracy improves by 48.7 percentage points on average across the 12 classification descendants. The worst-task clean-accuracy loss is 7.3 percentage points. The method recovers 79.5\% of the task-specific classification AT gain. Evaluation attacks the exact installed model, including with adaptive white-box attacks. Our analysis measures transferred representation stability and relates the remaining adversarial drift to downstream decision margins via an attack-relative sufficient criterion.
\end{abstract}

\section{Introduction}
\label{sec:intro}

Speech foundation models such as Wav2Vec2, WavLM, and SpeechT5 \citep{baevski2020wav2vec2,chen2022wavlm,ao2022speecht5} are often fine-tuned into task-specific \emph{descendants} before adversarial robustness becomes a deployment requirement. When this requirement arises, the defender may have the descendant's weights and clean unlabeled audio but lack its labels, fine-tuning data, or training pipeline. These resources may be proprietary, license-restricted, or no longer retained. Their absence complicates supervised task-specific adversarial training (AT) \citep{madry2018towards}, which requires downstream labels and separate robust training for each descendant. Robust-first methods face a mismatch: they require a robust backbone before specialization. Inference-time defenses offer another route, but leave the underlying model vulnerability unchanged and add inference-time computation, which our deployment setting excludes. We therefore study how to add robustness to existing descendants under these constraints while retaining their task-specific capabilities.

Speech makes this setting particularly relevant because downstream specialization often modifies the pretrained encoder itself. In many CLIP-based vision-language systems, the visual encoder is frozen, enabling replacement with a robust counterpart without retraining the downstream model \citep{schlarmann2024robust}. In speech, fine-tuning the pretrained encoder is common; wav2vec~2.0 \citep{baevski2020wav2vec2}, for example, is routinely fine-tuned for downstream tasks. Replacing these encoders would discard their specialization, so robustness must be added without overwriting it. Meeting this requirement with one shared update is demanding because the tasks need different information. Speaker identification relies on speaker characteristics that speech recognition aims to ignore. Emotion recognition uses paralinguistic variation that both may disregard. Yet all descendants process raw waveforms under the same minimum-SNR threat model. Adversarial vulnerabilities inherited from a common pretrained speech encoder can also persist after independent downstream fine-tuning \citep{wu2022characterizing,olivier2022watch}. This shared source of vulnerability motivates testing a common robustness update across tasks. Speech therefore provides a concrete instance of a broader post-hoc installation problem that can arise whenever downstream specialization modifies a shared pretrained encoder. We therefore ask:
\begin{center}
 \emph{Can robustness learned once at a speech foundation backbone be installed in already fine-tuned descendants without downstream labels, the original fine-tuning pipeline, or per-descendant AT?}
\end{center}

Installing robustness after specialization creates two obstacles. Write the descendant's encoder weights as $\theta_k=\theta_b+\tau_k$, where $\theta_b$ denotes the pretrained backbone weights and $\tau_k$ its specialization update. First, replacing $\theta_k$ with a robust backbone $\theta_r$ discards $\tau_k$. Adding a robustness update retains $\tau_k$ in parameter space, but its ability to reduce adversarial representation drift, defined as the feature change caused by an attack, may not transfer from $\theta_b$ to $\theta_k$. Second, the update may shift clean representations relative to the existing readout, potentially reducing their decision margins. The decision margin is the distance to the nearest decision boundary, and a correct prediction remains unchanged when adversarial drift stays below this margin. We therefore examine both drift reduction and how the residual drift compares with the decision margin. 

\begin{figure}[!tbp]
\centering
\figph{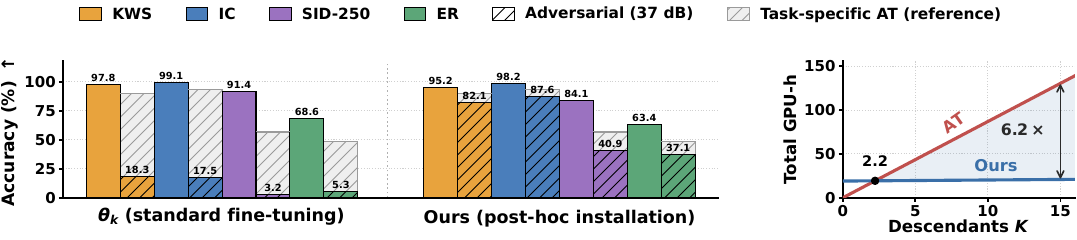}{20mm}
\caption{\textbf{Installed robustness after specialization.}
\emph{Left:} WavLM-large (primary backbone) classification descendants; solid bars show clean accuracy, hatched bars show pooled seven-attack robust accuracy, and gray hatched extensions show the task-specific AT robust-accuracy reference. \emph{Right:} mean compute across the evaluated backbones and tasks for $K$ descendants: task-specific AT averages 8.7 GPU-h per descendant, while installation averages 19.1 GPU-h once per backbone plus 0.12 GPU-h per descendant, breaking even at $K\approx2.2$. Table~\ref{tab:main} reports ASR and other backbones.}

\label{fig:works}
\end{figure}

We address these obstacles in two stages. \textbf{Stage~1} learns a task-agnostic robustness update $\drob$ once per backbone from unlabeled source audio to suppress adversarial drift. \textbf{Stage~2} installs the learned update in each descendant at the same fixed, untuned scale, then freezes the patched encoder and realigns only its linear readout using clean unlabeled downstream audio. The descendant's original predictions provide supervision, and a geometric-margin objective encourages larger margins. Neither stage uses downstream labels or downstream adversarial examples, and installation requires no original fine-tuning pipeline. The resulting performance and compute are summarized in Fig.~\ref{fig:works}.

\paragraph{Contributions.}
\textbf{(i) Robustness after specialization:} we formulate a post-hoc setting in which robustness is added after encoder specialization, without downstream labels, the original fine-tuning pipeline, or a task-matched robust model. \textbf{(ii) Two-stage label-free installation:} we learn one task-agnostic update per backbone, retain the specialization update through additive composition, and realign only the readout using clean unlabeled audio. \textbf{(iii) Drift and margin analysis:} we measure drift reduction and derive a sufficient margin condition for robustness within the evaluated attack pool. \textbf{(iv) Amortized robustness:} across three backbones and five tasks, one robustness update per backbone improves seven-attack robust accuracy by 48.7 percentage points on average across 12 classification descendants, with a worst-task clean-accuracy loss of 7.3 points. We recover 79.5\% of the task-specific AT gain across the classification tasks. At $K=15$ descendants per backbone, the amortized cost averages 16\% of task-specific AT per model across backbones and tasks.

\section{Related work}
\label{sec:related}

\paragraph{Robust foundation models and robust transfer.}
Foundation-level robustness is usually introduced \emph{before} downstream specialization. TeCoA \citep{mao2023tecoa} adversarially adapts CLIP with text supervision; FARE/Robust CLIP \citep{schlarmann2024robust} learns robust visual embeddings without text supervision; and LORE \citep{khodabandeh2025lore} uses constrained optimization to explicitly control clean-embedding deviation during robustification. Robust transfer learning then asks whether such robustness survives later adaptation, finding that freezing can preserve it while end-to-end fine-tuning can erode it \citep{shafahi2020adversarially}. We start after that adaptation has already occurred. Encoder replacement and robust-first adaptation are therefore informative references but operate under a different order of operations; Appendix~\ref{app:related} discusses these distinctions in more detail, including an objective-level comparison.

\paragraph{Weight-space transfer of learned updates.}
Parameter differences induced by fine-tuning can encode reusable behavior, motivating task arithmetic, weight interpolation, model soups, and interference-aware merging \citep{ilharco2023editing,ilharco2022patching,wortsman2022soups,yadav2023ties}. Robust Weight Signatures (RWS) \citep{cai2023rws} derive corruption-specific patches from pairs of standard and corruption-robust models, while \citet{dong2026tug} merge task vectors from naturally and adversarially fine-tuned vision-language models. These results motivate update reuse, but do not establish that an upstream adversarial-robustness update remains effective after heterogeneous downstream specialization. Our update is learned without knowledge of downstream tasks or a task-matched robust model, then installed into already specialized descendants and evaluated against adaptive waveform attacks. We therefore measure whether it still reduces adversarial representation drift in each descendant, rather than assuming that parameter-space composition preserves its functional effect.

\paragraph{Adversarial robustness in speech.}
Waveform attacks can induce speech-recognition failures \citep{carlini2018audio,schonherr2019adversarial,qin2019imperceptible}. In self-supervised speech, adversarial vulnerability inherited from shared pretraining can persist across downstream tasks and independently fine-tuned models \citep{wu2022characterizing,olivier2022watch}. Existing defenses include task-specific AT and inference-time defenses such as smoothing and purification \citep{olivier2021sequential,wu2023audiopure}. The persistence of vulnerability motivates the converse possibility that robustness may also transfer across descendants, but existing work does not address post-hoc installation. We instead modify already-specialized models using robustness learned upstream and only clean unlabeled audio downstream.

\paragraph{Operational distinction.}
The closest alternatives do not satisfy all conditions of our setting. Robust-first methods act before specialization; replacing the encoder would discard encoder-side specialization; task-vector robustness methods require a task-matched robust model or vector; and task-specific AT requires downstream supervision and a separate robust-training run. Our installation instead preserves specialization through additive composition and uses only the available model weights and clean unlabeled downstream audio. Appendix~\ref{app:positioning} tabulates these access assumptions.

\section{Method}
\label{sec:method}

\begin{figure}[!tbp]
\centering
\figph{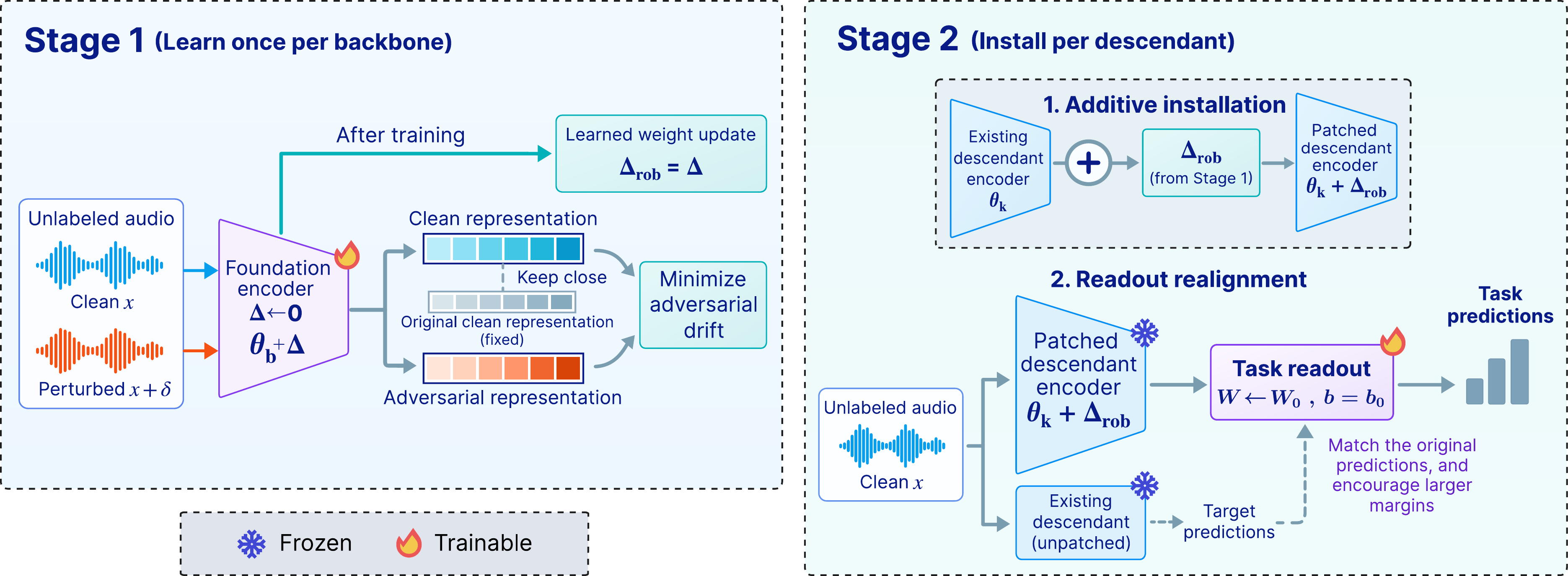}{43.2mm}
\caption{\textbf{Learn once, install per descendant.}
Starting from pretrained encoder $\thb$, downstream fine-tuning produces descendants $\thk=\thb+\tau_k$. \textbf{Stage~1:} unlabeled source audio is used once per backbone to learn a task-agnostic robustness update $\drob$, which reduces adversarial representation drift while explicitly minimizing changes to clean representations relative to the pretrained backbone. \textbf{Stage~2:} the learned update is first installed in each descendant by additive composition with fixed $\alpha=1$. The patched encoder is then frozen. We realign only the task readout using clean unlabeled downstream audio, initializing $W$ from $W_0$ and keeping $b=b_0$ fixed. The original unpatched descendant provides pseudo-targets, which are matched while encouraging larger geometric margins.}
\label{fig:method}
\end{figure}

\paragraph{Design logic.}
The two obstacles in Section~\ref{sec:intro} motivate our two-stage design (Fig.~\ref{fig:method}). Stage~1 learns a task-agnostic update once per backbone. Stage~2 installs it additively in each descendant, retaining the specialization update in parameter space, then freezes the patched encoder and realigns only its readout using clean unlabeled audio.

\subsection{Setting and threat model}
\label{sec:threat}
Let $\thb$ denote the pretrained encoder weights. Downstream fine-tuning produces a task-specific descendant $\thk=\thb+\tau_k$, where $\tau_k$ is the specialization-induced parameter change. Let $h_\theta(x)$ denote the final-layer encoder representation, mean-pooled for utterance classification and retained frame-wise for CTC. The descendant's original linear readout is $g_0(z)=W_0z+b_0$. We learn the robustness update from unlabeled source audio $\Ds$ and realign the readout using clean unlabeled in-distribution audio $\Dk^{\mathrm{cal}}$ held out from downstream specialization. To normalize Stage~1 across backbones, we measure representation distances in units of $C$, the mean $\ell_2$ norm of the final-layer frame representations on held-out source audio. The $1/C^2$ factor in Eq.~\ref{eq:robustify} scales both terms equally, leaving the minimizer unchanged while normalizing the objective scale across backbones.

For waveform $x\in[-1,1]^n$, define the SNR-constrained threat set
\begin{equation}
\Delta_S(x)=\left\{\delta:\ \|\delta\|_2\le\|x\|_2 10^{-S/20},\; x_i+\delta_i\in[-1,1]\ \forall i\right\}.
\label{eq:threat}
\end{equation}
We set $S=37$\,dB, so every feasible perturbation has SNR of at least $37$\,dB. Headline evaluation uses the worst outcome per example across the fixed seven-attack pool in Table~\ref{tab:attacks}. Every attack targets the exact model being evaluated. For our full method, this includes the installed robustness update and realigned readout. The psychoacoustic attack additionally obeys a time--frequency masking constraint. Appendix~\ref{app:perceptual} characterizes the $37$\,dB operating point and the psychoacoustic attack.

\subsection{Stage 1: learn once per backbone}
\label{sec:patch}

Starting from $\Delta=0$, let $H_\Delta(x)$ denote $1/\sqrt{T}$ times the flattened sequence of $T$ final-layer frame representations of the patched backbone $\thb+\Delta$, with $H_0$ for the original representation. We learn
\begin{equation}
\fontsize{9.5}{11}\selectfont
\drob=\arg\min_\Delta\ \frac{1}{C^2}\,\mathbb{E}_{x\sim\Ds}\!\left[
\max_{\delta\in\Delta_S(x)}
\bigl\|H_\Delta(x+\delta)-\operatorname{sg}[H_\Delta(x)]\bigr\|_2^2
+\lambda\bigl\|H_\Delta(x)-H_0(x)\bigr\|_2^2\right].
\label{eq:robustify}
\end{equation}
We approximate the inner maximization with a PGD attack. The first term minimizes worst-case adversarial drift of the frame representations from their current clean values, with $\operatorname{sg}$ blocking gradients through the clean reference. The second term minimizes changes to clean frame representations relative to the original backbone. Unlike using the original clean representation as a single fixed target, our objective separates adversarial stability from clean-representation preservation. Tables~\ref{tab:main} and~\ref{tab:ablations} compare against the FARE-style objective and ablate the anchor and stop-gradient choices. We denote the resulting robust backbone by $\thr=\thb+\drob$.

\subsection{Stage 2: install per descendant}
\label{sec:realign}

Stage~2 first installs the learned update in descendant $k$ by additive composition,
$\thka=\thk+\alpha\drob=\thb+\tau_k+\alpha\drob$.
This retains $\tau_k$ in the parameter decomposition, whereas replacing $\thk$ with $\thr$ would discard it. All headline results use fixed, untuned $\alpha=1$; Figure~\ref{fig:audits}b reports a representative sweep over $\alpha$. Retaining $\tau_k$, however, does not guarantee that $\drob$ retains its robustness effect after specialization; we empirically test this in Section~\ref{sec:results-mechanism}. Because installation may shift clean representations relative to the original readout, we then freeze $\thka$ and realign the readout by updating only $W$, keeping $b=b_0$. For each clean calibration utterance $x\sim\Dk^{\mathrm{cal}}$, the original descendant provides the pseudo-target. For classification,
$\hat y(x)=\arg\max_i[W_0h_{\thk}(x)+b_0]_i$.
For ASR, we obtain a pseudo-transcript by collapsing the original descendant's greedy frame-level CTC predictions. For class $c$ and representation $z$, define the signed geometric margin
\begin{equation}
m_c(z;W,b)=\min_{j\neq c}\frac{\langle w_c-w_j,z\rangle+(b_c-b_j)}{\|w_c-w_j\|_2}.
\label{eq:geom-margin}
\end{equation}
Starting from $W_0$, realignment minimizes
\begin{equation}
\min_W\ \mathbb{E}_{x\sim\Dk^{\mathrm{cal}}}\!\left[
\mathcal{L}_{\mathrm{task}}(Wh_{\thka}(x)+b_0,\hat y(x))
+\beta\,\max\!\left(0,\ \gamma-m_{\hat y(x)}(h_{\thka}(x);W,b_0)\right)\right].
\label{eq:realign}
\end{equation}
For classification, $\mathcal{L}_{\mathrm{task}}$ is cross-entropy. The first term preserves the original descendant's clean predictions on the patched representations, while the second penalizes pseudo-label margins below $\gamma$. Each normalized logit gap is the signed distance to a pairwise decision hyperplane, and $m_c$ takes the minimum over competing classes. Neither $\beta$ nor $\gamma$ is selected using downstream adversarial examples.

For CTC-based ASR, the prediction-matching term is the CTC loss between the realigned model's output and this pseudo-transcript, while the margin term is applied only to frames assigned a nonblank token by the original descendant. Appendix~\ref{app:asr-realign} gives the exact ASR procedure. Given the learned $\drob$, Stage~2 therefore requires only the descendant weights and clean unlabeled in-distribution calibration audio, with no downstream labels, downstream adversarial examples, or access to the original specialization pipeline. Appendix~\ref{app:dataeff} further studies sensitivity to the calibration-set size across classification tasks.

\section{Analysis: from robust representations to robust predictions}
\label{sec:analysis}
We use two complementary measurements to connect representation stability to robust \emph{predictions}. First, we test whether installing $\drob$ reduces adversarial representation drift after specialization, since an update optimized at $\thb$ need not have the same effect at $\thk$. Second, we compare the residual drift with the decision margin, since lower drift alone does not ensure prediction stability. Both measurements use the descendant test split, with attacks targeting the exact model being evaluated.

\subsection{Drift reduction after installation}
\label{sec:drift}
For classification, we measure representation drift using the same seven-attack pool as RA. For each example $x$, let $\delta_{a,\theta}(x)$ be the valid candidate returned by attack $a\in\mathcal A$. We select the candidate with the lowest ground-truth geometric margin,
\begin{equation}
a_\theta^\star(x)\in\arg\min_{a\in\mathcal A}
 m_{y_{\mathrm{gt}}}(h_\theta(x+\delta_{a,\theta}(x));W,b),
\qquad \delta_\theta^\star(x)=\delta_{a_{\theta}^\star(x),\theta}(x).
\label{eq:pool-selector-main}
\end{equation}
Pooled RA counts an example as robust only if all attacks in the pool fail. To make the drift measurement reflect the same per-example criterion, we retain the returned perturbation with the lowest ground-truth geometric margin. We then define the mean representation drift under this selected perturbation,
\begin{equation}
R_\theta=\mathbb{E}_{x\sim\Dk^{\mathrm{test}}}\!\left[
\left\|h_\theta(x+\delta_\theta^\star(x))-h_\theta(x)\right\|_2
\right].
\label{eq:drift}
\end{equation}
The selected perturbation also depends on the evaluated readout $(W,b)$, which we suppress in the notation for brevity. Lower $R_\theta$ indicates less attack-induced representation change under the evaluated attack pool.

\paragraph{Limits of drift transfer.}
Whether additive installation reduces mean drift, $R_{\thk+\drob}<R_{\thk}$, is an empirical question, not a consequence of parameter addition. Because the map from parameters to input sensitivity is nonlinear, drift suppression learned at $\thb$ need not persist after specialization to $\thk=\thb+\tau_k$. Individual examples may improve even when mean drift does not, while readout realignment can recover margin loss and provide additional robustness without changing the encoder. Drift transfer may depend on specialization, source-to-downstream match, and task difficulty. Table~\ref{tab:factors} characterizes these factors on the primary backbone; with only four descendants, we treat the comparison as descriptive and do not fit a predictive model. Appendix~\ref{app:lora} also evaluates the same installation procedure on LoRA-specialized descendants.

\subsection{A sufficient margin condition for robust predictions}
\label{sec:margins}
Mean drift alone does not determine robust prediction; its effect depends on the available decision margin. We therefore compare each example's drift with its clean geometric margin. For an example $x$, define the clean geometric margin $m(x)=m_{y_{\mathrm{gt}}}(h_\theta(x);W,b)$ using Eq.~\ref{eq:geom-margin}. Let $r_\theta^\star(x)=h_\theta(x+\delta_\theta^\star(x))-h_\theta(x)$ denote the representation change under the selected perturbation.
\begin{margincrit}
\label{prop:margin}
If $x$ is clean-correct and $m(x)>\|r_\theta^\star(x)\|_2$, every returned perturbation in the seven-attack pool preserves the correct prediction.
\end{margincrit}
\textit{Proof sketch.}
Let $c=y_{\mathrm{gt}}$ and $r=r_\theta^\star(x)$. For any $j\neq c$, Cauchy--Schwarz gives
\[
m_{c,j}(h_\theta(x)+r)\ge m_{c,j}(h_\theta(x))-\|r\|_2
\ge m(x)-\|r\|_2>0.
\]
Thus the selected perturbation preserves class $c$. Since Eq.~\ref{eq:pool-selector-main} selects the returned candidate with the lowest ground-truth geometric margin, every other returned candidate also has positive margin and is therefore correct.

This attack-relative condition applies only to the returned perturbations; it does not certify robustness over the full threat set. It links the two mechanisms: Stage~1 targets lower representation drift, while readout realignment encourages larger pseudo-label margins. On the test split, we evaluate true-label margins and report the stable fraction
$S_{\mathcal A}=\Pr[\,x\text{ clean-correct and }m(x)>\|r_\theta^\star(x)\|_2\,]$.
Because $S_{\mathcal A}$ is measured over all test examples, it is directly comparable with pooled RA. Since the condition is sufficient but not necessary, $S_{\mathcal A}\le\RA$; the gap consists of examples that survive all seven attacks without satisfying it. Figure~\ref{fig:mechanism} reports the mean clean geometric margin, mean selected representation drift, and $S_{\mathcal A}$ for the original descendant, additive installation, and the full method. For CTC-based ASR, the margin argument applies only at frame level, so we evaluate sequence robustness directly using adversarial WER. Appendix~\ref{app:mechanism} provides additional details on the drift and margin analysis.

\section{Experimental setup}
\label{sec:setup}

\begin{table}[t]
\centering
\caption{\textbf{Fixed seven-attack untargeted evaluation at $37$\,dB.} Accuracy (\%, \up) on the four classification descendants of the primary backbone, WavLM-large. Each attack is generated against the model in its column; pooled RA requires all seven attacks to fail. $^{\dagger}$ marks mechanism-aware adaptive attacks; the psychoacoustic attack additionally satisfies a time--frequency masking constraint. Attack protocol and settings are given in Appendix~\ref{app:attack-protocol}.}
\label{tab:attacks}
\small
\begin{adjustbox}{max width=\textwidth}
\begin{tabular}{@{}l *{12}{c}}
\toprule
& \multicolumn{3}{c}{KWS}
& \multicolumn{3}{c}{IC}
& \multicolumn{3}{c}{SID-250}
& \multicolumn{3}{c}{ER} \\
\cmidrule(lr){2-4}\cmidrule(lr){5-7}\cmidrule(lr){8-10}\cmidrule(lr){11-13}
Attack & $\thk$ & Ours & AT ref. & $\thk$ & Ours & AT ref. & $\thk$ & Ours & AT ref. & $\thk$ & Ours & AT ref. \\
\midrule
AutoPGD \citep{croce2020reliable}
  & 19.1 & 85.8 & 90.2 & 18.3 & 88.1 & 93.8 & 3.6 & 44.3 & 56.9 & 5.3 & 40.5 & 49.2 \\
C\&W \citep{carlini2018audio}
  & 18.9 & 85.6 & 90.9 & 18.1 & 88.1 & 94.0 & 3.6 & 42.9 & 57.8 & 5.5 & 40.4 & 48.8 \\
Psychoacoustic \citep{qin2019imperceptible}
  & 23.7 & 90.3 & 92.5 & 21.5 & 91.7 & 94.5 & 7.2 & 65.1 & 68.4 & 7.0 & 48.9 & 54.1 \\
\addlinespace[2pt]
Representation drift$^{\dagger}$
  & 22.3 & 84.3 & 92.6 & 20.4 & 88.5 & 93.9 & 5.8 & 46.2 & 65.0 & 11.8 & 44.6 & 56.4 \\
Margin minimization$^{\dagger}$
  & 19.7 & 84.9 & 91.7 & 19.3 & 89.5 & 94.7 & 4.2 & 48.8 & 61.6 & 6.5 & 41.5 & 52.9 \\
Drift $+$ margin$^{\dagger}$
  & 20.2 & 83.2 & 91.8 & 19.2 & 87.8 & 94.3 & 4.7 & 45.3 & 65.2 & 9.2 & 37.4 & 53.7 \\
\addlinespace[2pt]
SPSA \citep{uesato2018adversarial}
  & 49.4 & 90.4 & 92.0 & 43.6 & 91.9 & 95.1 & 27.5 & 63.7 & 68.4 & 38.1 & 57.3 & 58.5 \\
\midrule
\rowcolor{oursrow}
\textbf{Pooled robust accuracy}
  & \textbf{18.3} & \textbf{82.1} & \textbf{90.1} & \textbf{17.5} & \textbf{87.6} & \textbf{93.8} & \textbf{3.2} & \textbf{40.9} & \textbf{56.8} & \textbf{5.3} & \textbf{37.1} & \textbf{48.6} \\
\bottomrule
\end{tabular}
\end{adjustbox}
\end{table}

We evaluate three pretrained speech backbones spanning contrastive learning, masked prediction with denoising, and cross-modal pretraining. We specialize each backbone to five downstream tasks: keyword spotting (KWS), intent classification (IC), speaker identification (SID-250; a fixed 250-speaker VoxCeleb1 subset), automatic speech recognition (ASR), and emotion recognition (ER). WavLM-large is the primary backbone; wav2vec2-large and SpeechT5 assess whether the method generalizes across backbones. Unless stated otherwise, headline results use descendants obtained by full encoder fine-tuning. LoRA descendants provide an additional specialization regime (Appendix~\ref{app:lora}). Appendix~\ref{app:setup-main} gives dataset, model, optimization, split, and seed details.

\paragraph{Access-matched comparisons.}
Post-hoc comparison baselines receive the same deployment-time information as our method: descendant weights and clean unlabeled downstream audio. Encoder-changing baselines receive the same label-free readout realignment to control for readout misalignment; checkpoint interpolation and TIES select merge settings using only the clean validation split. Robust-first adaptation and task-specific AT use downstream supervision and therefore serve as references rather than access-matched alternatives.

\paragraph{Robustness evaluation.}
All adversarial examples target the exact model being evaluated. Classification uses a fixed seven-attack pool: AutoPGD, C\&W, an SNR-constrained psychoacoustic attack, three mechanism-aware adaptive attacks, and query-limited SPSA. An example is robust only if all seven attacks fail. ASR uses the same pool with ASR-specific objectives; Table~\ref{tab:main} reports adversarial WER. Every retained perturbation is verified against Eq.~\ref{eq:threat}. The adaptive attacks, SPSA, and the attack-strength sweep in Fig.~\ref{fig:audits}a provide complementary checks against gradient obfuscation. Appendix~\ref{app:attacks} gives the full robustness-evaluation protocol, perceptual and psychoacoustic details, and a targeted-ASR scope check.

\paragraph{Metrics and uncertainty.}
Classification reports clean accuracy (CA) and pooled robust accuracy (RA); ASR reports clean and adversarial WER. We also report $T$, the mean percentage of task-specific AT gain recovered across the four classification tasks. Table~\ref{tab:main} reports bootstrap standard errors from $1000$ shared test-set resamples, and Appendix~\ref{app:setup-main} reports variability across three independent specialization seeds. The calibration split is reserved before downstream fine-tuning, disjoint from the validation and test sets, and used only for readout realignment and post-hoc analyses. Validation is reserved for explicitly reported reference selections, including merge coefficients.

\begin{table}[t]
\centering
\caption{\textbf{Main comparison: post-hoc robustness after specialization.}
Classification cells report clean / pooled robust accuracy (\%, $\uparrow$); ASR reports clean / adversarial WER (\%, $\downarrow$). $\pm$ terms are bootstrap standard errors from $1000$ shared test-set resamples. $T$ is the mean percentage of task-specific AT gain recovered across the four classification tasks; ASR is reported separately in WER and excluded from $T$. Encoder-changing comparison baselines receive the same label-free realignment; $^{\ddagger}$ marks merge coefficients selected using clean validation only. WavLM-large is the primary backbone; wav2vec2-large and SpeechT5 assess generalization across backbones. Access keys: U clean unlabeled downstream audio, L labeled downstream audio, P original specialization pipeline, AT downstream adversarial training.}
\label{tab:main}
\footnotesize
\setlength{\tabcolsep}{3.1pt}
\renewcommand{\arraystretch}{1.00}
\setlength{\aboverulesep}{1.0pt}\setlength{\belowrulesep}{1.4pt}
\begin{adjustbox}{max width=\textwidth}
\begin{tabular}{@{}l c cccc c c@{}}
\toprule
& & \multicolumn{4}{c}{Acc. (\%) \up}
&
& \multicolumn{1}{c}{WER (\%) \down} \\
\cmidrule(lr){3-6}\cmidrule(lr){8-8}
Method & Access & KWS & IC & SID-250 & ER & $\overline{T}$ (\%) \up & ASR \\
\midrule
\bbgrp{8}{WavLM-large {\normalfont\itshape (primary backbone)}}
\addlinespace[1pt]
\tblrowindent $\thk$ (standard fine-tuning) & -- & \sepair{97.8}{0.3}{18.3}{0.7} & \sepair{99.1}{0.2}{17.5}{0.6} & \sepair{91.4}{0.6}{3.2}{0.4} & \sepair{68.6}{0.6}{5.3}{0.3} & 0.0 & \sepair{8.2}{0.3}{91.5}{1.0} \\
\addlinespace[1pt]
\multicolumn{8}{@{}l}{\itshape\color{rulecol}Post-hoc routes (no downstream labels)}\\[1pt]
\tblrowindent Encoder replacement ($\thk\rightarrow\thr$) $+$ realignment & U & \sepair{76.5}{0.8}{60.8}{1.0} & \sepair{81.4}{0.6}{66.5}{0.7} & \sepair{65.5}{1.1}{21.2}{0.9} & \sepair{48.6}{0.7}{19.1}{0.5} & 47.2 & \sepair{19.6}{0.4}{36.7}{0.6} \\
\tblrowindent Checkpoint interpolation \citep{ilharco2022patching}$^{\ddagger}$ $+$ realignment & U & \sepair{91.5}{0.5}{66.9}{0.9} & \sepair{92.0}{0.4}{73.8}{0.7} & \sepair{78.5}{1.0}{31.5}{1.1} & \sepair{58.9}{0.6}{28.0}{0.5} & 61.7 & \sepair{15.4}{0.4}{48.1}{0.7} \\
\tblrowindent TIES merge \citep{yadav2023ties}$^{\ddagger}$ $+$ realignment & U & \sepair{93.8}{0.4}{76.2}{0.7} & \sepair{95.1}{0.4}{84.1}{0.6} & \sepair{81.2}{0.8}{34.2}{1.0} & \sepair{62.1}{0.7}{32.5}{0.6} & 72.1 & \sepair{12.3}{0.2}{35.8}{0.5} \\
\tblrowindent FARE-style update \citep{schlarmann2024robust} $+$ realignment & U & \sepair{90.6}{0.6}{76.9}{0.8} & \sepair{82.9}{0.6}{71.0}{0.7} & \sepair{76.0}{0.9}{28.6}{1.1} & \sepair{55.2}{0.7}{26.9}{0.6} & 62.3 & \sepair{20.5}{0.5}{38.4}{0.6} \\
\tblrowindent Patch only ($\thk+\drob$) & -- & \sepair{94.0}{0.5}{78.5}{0.7} & \sepair{91.3}{0.5}{80.4}{0.8} & \sepair{73.3}{1.0}{31.4}{1.0} & \sepair{46.3}{0.8}{23.7}{0.6} & 65.3 & \sepair{14.1}{0.4}{37.2}{0.6} \\
\addlinespace[1pt]
\rowcolor{oursrow}
\tblrowindent \textbf{Ours (install $+$ realign)} & \textbf{U} & \sepair{95.2}{0.4}{82.1}{0.6} & \sepair{98.2}{0.2}{87.6}{0.5} & \sepair{84.1}{0.8}{40.9}{1.1} & \sepair{63.4}{0.6}{37.1}{0.7} & \textbf{81.1} & \sepair{11.0}{0.3}{30.7}{0.5} \\
\addlinespace[1pt]
\multicolumn{8}{@{}l}{\itshape\color{rulecol}Robust-first / supervised references}\\[1pt]
\tblrowindent Robust-first (FARE-style): frozen encoder $+$ supervised head & L & \sepair{80.0}{0.7}{62.4}{1.0} & \sepair{82.2}{0.6}{64.6}{0.7} & \sepair{71.5}{1.1}{19.2}{0.8} & \sepair{53.8}{0.7}{16.7}{0.5} & 44.8 & \sepair{18.3}{0.4}{35.8}{0.7} \\
\tblrowindent Robust-first (FARE-style): full clean fine-tuning & L+P & \sepair{96.6}{0.3}{34.2}{0.9} & \sepair{97.4}{0.3}{29.6}{0.8} & \sepair{88.2}{0.8}{11.7}{0.8} & \sepair{64.1}{0.6}{9.9}{0.3} & 16.1 & \sepair{9.8}{0.3}{67.1}{0.8} \\
\tblrowindent Task-specific waveform AT \citep{madry2018towards} \textit{(reference)} & L+AT & \sepair{94.5}{0.4}{90.1}{0.5} & \sepair{96.6}{0.3}{93.8}{0.4} & \sepair{79.3}{0.9}{56.8}{1.2} & \sepair{60.2}{0.7}{48.6}{0.8} & 100.0 & \sepair{14.3}{0.4}{21.8}{0.5} \\
\midrule
\bbgrp{8}{wav2vec2-large}
\addlinespace[1pt]
\tblrowindent $\thk$ (standard fine-tuning) & -- & \sepair{96.3}{0.3}{14.7}{0.7} & \sepair{98.2}{0.2}{18.9}{0.6} & \sepair{86.3}{0.7}{2.8}{0.4} & \sepair{65.0}{0.6}{0.2}{0.1} & 0.0 & \sepair{9.6}{0.3}{93.9}{1.1} \\
\tblrowindent FARE-style update $+$ realignment & U & \sepair{87.1}{0.6}{66.0}{0.9} & \sepair{90.3}{0.5}{70.6}{0.8} & \sepair{71.8}{1.1}{31.5}{1.1} & \sepair{54.7}{0.8}{24.5}{0.6} & 62.9 & \sepair{23.7}{0.5}{44.5}{0.7} \\
\rowcolor{oursrow}
\tblrowindent \textbf{Ours (install $+$ realign)} & \textbf{U} & \sepair{95.4}{0.4}{72.2}{0.8} & \sepair{97.1}{0.3}{78.4}{0.6} & \sepair{81.6}{0.8}{42.1}{1.0} & \sepair{62.7}{0.7}{34.8}{0.6} & \textbf{78.4} & \sepair{12.2}{0.3}{29.7}{0.4} \\
\tblrowindent Task-specific waveform AT \textit{(reference)} & L+AT & \sepair{92.8}{0.5}{88.9}{0.7} & \sepair{92.9}{0.4}{86.5}{0.5} & \sepair{73.8}{1.0}{59.7}{1.1} & \sepair{56.8}{0.7}{43.9}{0.7} & 100.0 & \sepair{14.5}{0.4}{20.8}{0.4} \\
\midrule
\bbgrp{8}{SpeechT5}
\addlinespace[1pt]
\tblrowindent $\thk$ (standard fine-tuning) & -- & \sepair{97.0}{0.3}{11.5}{0.6} & \sepair{96.1}{0.3}{13.9}{0.6} & \sepair{83.2}{0.9}{1.0}{0.2} & \sepair{65.4}{0.6}{1.2}{0.1} & 0.0 & \sepair{13.0}{0.4}{97.2}{1.1} \\
\tblrowindent FARE-style update $+$ realignment & U & \sepair{85.5}{0.6}{66.9}{0.9} & \sepair{81.4}{0.6}{67.0}{0.8} & \sepair{70.5}{1.0}{22.1}{0.9} & \sepair{52.8}{0.7}{18.9}{0.5} & 58.9 & \sepair{27.4}{0.5}{52.6}{0.7} \\
\rowcolor{oursrow}
\tblrowindent \textbf{Ours (install $+$ realign)} & \textbf{U} & \sepair{94.9}{0.4}{74.2}{0.8} & \sepair{93.6}{0.5}{80.9}{0.7} & \sepair{78.8}{0.9}{34.8}{1.0} & \sepair{63.7}{0.6}{28.0}{0.6} & \textbf{78.8} & \sepair{15.2}{0.4}{35.0}{0.6} \\
\tblrowindent Task-specific waveform AT \textit{(reference)} & L+AT & \sepair{92.4}{0.4}{89.6}{0.6} & \sepair{91.8}{0.5}{88.9}{0.5} & \sepair{74.5}{1.0}{50.1}{1.2} & \sepair{58.9}{0.7}{36.1}{0.6} & 100.0 & \sepair{15.1}{0.4}{28.4}{0.5} \\
\bottomrule
\end{tabular}
\end{adjustbox}
\end{table}

\section{Robustness transfer after specialization}
\label{sec:results-transfer}
At fixed, untuned $\alpha=1$, post-hoc installation improves seven-attack RA by 48.7 points on average across the 12 classification descendants (Table~\ref{tab:main}), with a worst-task clean-accuracy loss of 7.3 points. The method recovers 79.5\% of the task-specific AT gain. On the primary backbone, additive installation and readout realignment are complementary: additive installation provides most of the robustness gain but reduces clean accuracy by 13.0 points on average, while realignment recovers 9.0 of those points (69.2\%) and adds 8.4 RA points on average with the encoder frozen. Without the robustness update, realignment provides only 4.0\% of the full robustness gain (Table~\ref{tab:ablations}), indicating that readout repair alone explains little of the improvement.

\paragraph{What the post-hoc baselines test.}
Encoder replacement tests whether a robust backbone can substitute for the descendant; it underperforms additive installation despite the same label-free realignment, consistent with discarding $\tau_k$. Checkpoint interpolation and TIES test generic parameter-space composition. Using the same additive installation and readout realignment, the FARE-style baseline replaces our Stage~1 learning objective with a FARE-style objective. It recovers 62.3\% of task-specific AT gain on the primary backbone. Together with patch-only and realignment-only controls, these comparisons distinguish \emph{what} update is learned, \emph{how} it is installed, and \emph{whether} the readout is realigned.

\paragraph{Order of operations and amortization.}
Robust-first baselines introduce robustness before specialization. On the primary backbone, freezing the robust encoder yields higher robust accuracy but lower clean task performance than subsequent clean fine-tuning, which improves task fit but substantially reduces robustness. Our method reverses this order: Stage~1 is learned once per backbone and Stage~2 is applied to each already-specialized descendant. Because the Stage~1 cost is amortized, mean costs across backbones and tasks break even with task-specific AT at $K\approx2.2$ descendants and fall to 16\% of task-specific AT cost per descendant at $K=15$ (Appendix~\ref{app:extended}).

\section{From restored stability to robust predictions}
\label{sec:results-mechanism}

\begin{figure}[H]
\centering
\includegraphics[width=0.85\textwidth]{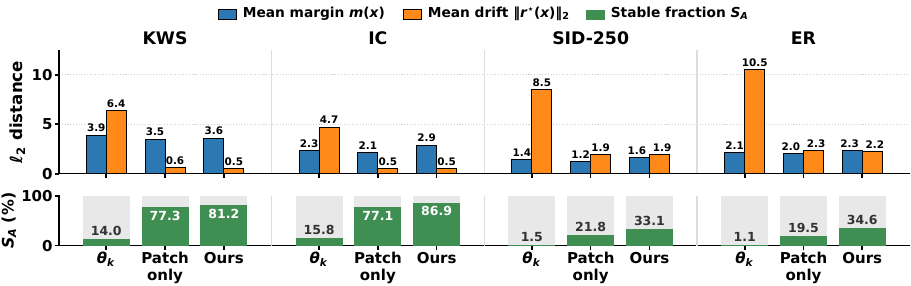}
\caption{\textbf{How restored stability becomes a robust prediction.}
\emph{Upper:} mean clean geometric margin $m(x)$ and mean representation drift $R_\theta$ under the selected perturbation, for $\theta_k$, patch only, and the full method. \emph{Lower:} stable fraction $S_{\mathcal A}$, the fraction of test examples that are clean-correct and satisfy the margin criterion, hence a lower bound on pooled robust accuracy. The upper panel reports mean margin and mean drift across the test split, whereas $S_{\mathcal A}$ compares them per utterance; thus, mean margin can exceed mean drift even when many individual examples fail the criterion.}
\label{fig:mechanism}
\end{figure}

Following the analysis in Section~\ref{sec:analysis}, Fig.~\ref{fig:mechanism} examines drift and margins on the primary backbone, WavLM-large; Table~\ref{tab:main} reports robustness results for wav2vec2-large and SpeechT5. Drift decreases on all four descendants. The full method reduces mean drift by factors of $12.8$, $9.4$, $4.5$, and $4.8$ on KWS, IC, SID-250, and ER, respectively. The drift measurements use the selected perturbations defined in Section~\ref{sec:drift}. Almost all drift reduction occurs during additive installation; readout realignment does not modify the encoder. Realignment addresses margin loss. Installation reduces mean clean geometric margin by $0.1$--$0.4$, and realignment more than recovers this loss on three of the four tasks. Additive installation and readout realignment thus address opposite sides of the sufficient margin criterion. The stable fraction $S_{\mathcal A}$ increases after installation and again after realignment on every task. For the full method, $S_{\mathcal A}$ is within $2.5$ RA points of pooled RA on KWS, IC, and ER, while the bound is looser on SID-250 ($S_{\mathcal A}=33.1\%$ versus $\RA=40.9\%$).

\begin{figure}[!htbp]
\centering
\includegraphics[width=0.85\textwidth]{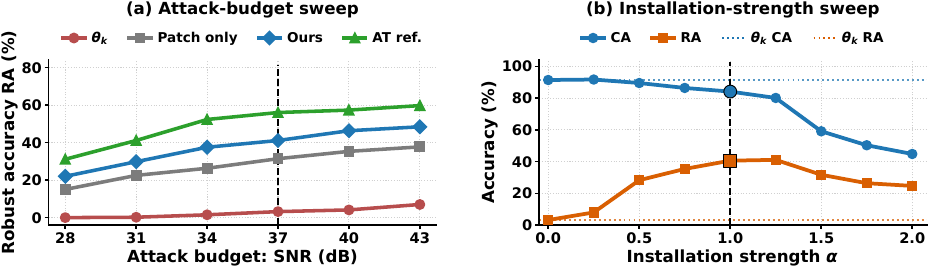}
\caption{\textbf{Attack-budget and installation-strength audits.} Both panels use the SID-250 descendant of WavLM-large, where installation incurs the largest clean-accuracy loss ($7.3$ points), placing the method under its least favourable observed trade-off.
\emph{(a)} Robust accuracy across attack budgets in 3\,dB steps; the dashed line marks the $37$\,dB operating point.
\emph{(b)} Clean and robust accuracy across $\alpha$; the dashed line marks the fixed, untuned operating point $\alpha=1$.}
\label{fig:audits}
\label{fig:snrsweep}
\label{fig:alphasweep}
\end{figure}

\paragraph{Audits: attack budget and installation strength.}
On SID-250, RA decreases monotonically as attack strength increases for every configuration (Fig.~\ref{fig:audits}a), providing an additional check against gradient masking. The installation sweep (Fig.~\ref{fig:audits}b) supports fixed $\alpha=1$: increasing $\alpha$ to $1.25$ improves RA by only $0.4$ points while reducing clean accuracy by $4.0$ points. Beyond $\alpha=1.25$, both CA and RA fall sharply.

\section{Ablations and controls}
\label{sec:ablations}

Table~\ref{tab:ablations} reports per-task ablations on the primary backbone. In Stage~1, replacing adversarial perturbations with random SNR-matched noise ($\Delta_{\mathrm{noise}}$) lowers mean RA by 47.6 points. Removing stop-gradient costs 6.7 mean RA points, while removing the clean anchor lowers mean CA by 20.6. In Stage~2, removing the geometric-margin term lowers mean RA by 5.4 points; using an unnormalized logit margin (Eq.~\ref{eq:geom-margin} without the denominator) lowers it by 5.5. Both margin ablations hurt SID-250 and ER most, the tasks with the smallest post-installation mean margin--drift gaps (Fig.~\ref{fig:mechanism}). Label-free realignment is within 1.1 RA points of the 10\%-label reference on every classification task. Realignment alone on the unpatched descendant recovers only 4.0\% of the full method's mean RA gain.

\begin{table}[t]
\centering
\caption{\textbf{Ablations, controls, and supervision references on the primary backbone.}
Classification cells report clean / pooled robust accuracy (\%, \up); ASR reports clean / adversarial WER (\%, \down). Stage~1, Stage~2, and control rows use no downstream labels; supervision-reference rows replace pseudo-targets with the indicated label fraction under the same $W$-only fit, with $b=b_0$ fixed.}
\label{tab:ablations}
\scriptsize
\setlength{\tabcolsep}{5.0pt}
\renewcommand{\arraystretch}{0.94}
\setlength{\aboverulesep}{1.0pt}\setlength{\belowrulesep}{1.4pt}
\begin{tabularx}{0.85\textwidth}{@{}l *{5}{>{\centering\arraybackslash}X}@{}}
\toprule
& \multicolumn{4}{c}{Acc. (\%) \up} & \multicolumn{1}{c}{WER (\%) \down} \\
\cmidrule(lr){2-5}\cmidrule(lr){6-6}
Configuration & KWS & IC & SID-250 & ER & ASR \\
\midrule
\rowcolor{oursrow}
\tblrowindent \textbf{Ours (full method)} & 95.2\,/\,82.1 & 98.2\,/\,87.6 & 84.1\,/\,40.9 & 63.4\,/\,37.1 & 11.0\,/\,30.7 \\
\grp{6}{Stage 1 robustness update}
\tblrowindent w/o stop-gradient              & 91.2\,/\,72.8 & 93.5\,/\,78.3 & 77.0\,/\,36.2 & 56.3\,/\,33.5 & 17.3\,/\,44.1 \\
\tblrowindent w/o clean anchor ($\lambda{=}0$) & 74.8\,/\,53.6 & 78.1\,/\,61.1 & 60.0\,/\,28.1 & 45.8\,/\,27.5 & 26.2\,/\,60.5 \\
\tblrowindent w/o adversary ($\Delta_{\mathrm{noise}}$) & 96.1\,/\,23.7 & 98.1\,/\,21.3 & 80.7\,/\,4.1 & 64.0\,/\,8.1 & 9.4\,/\,81.5 \\
\grp{6}{Stage 2 readout realignment}
\tblrowindent w/o realignment (patch only) & 94.0\,/\,78.5 & 91.3\,/\,80.4 & 73.3\,/\,31.4 & 46.3\,/\,23.7 & 14.1\,/\,37.2 \\
\tblrowindent w/o margin ($\beta{=}0$) & 95.8\,/\,77.9 & 98.1\,/\,83.5 & 84.3\,/\,33.7 & 63.5\,/\,31.2 & 10.8\,/\,33.6 \\
\tblrowindent Unnormalized logit margin & 95.2\,/\,77.8 & 97.4\,/\,83.1 & 83.9\,/\,33.4 & 63.1\,/\,31.3 & 12.0\,/\,34.2 \\
\grp{6}{Supervision references}
\tblrowindent Ours ($5\%$ supervised realignment) & 95.2\,/\,82.0 & 98.3\,/\,87.2 & 84.2\,/\,40.7 & 63.3\,/\,37.4 & 11.0\,/\,30.6 \\
\tblrowindent Ours ($10\%$ supervised realignment) & 95.5\,/\,82.5 & 98.2\,/\,88.1 & 84.3\,/\,40.0 & 63.5\,/\,38.2 & 11.1\,/\,30.4 \\
\tblrowindent Ours ($100\%$ supervised realignment) & 96.9\,/\,84.9 & 98.9\,/\,88.4 & 85.4\,/\,42.6 & 64.8\,/\,41.5 & 10.7\,/\,28.7 \\
\grp{6}{Control}
\tblrowindent Realignment only (unpatched $\thk$) & 96.2\,/\,21.6 & 98.4\,/\,19.4 & 90.0\,/\,5.1 & 67.9\,/\,6.3 & 8.4\,/\,87.2 \\
\bottomrule
\end{tabularx}
\end{table}

\section{Limitations}
\label{sec:limitations}

Our evaluation focuses on digital waveform perturbations under the stated SNR-constrained threat model; physical playback and re-recording are considered a separate over-the-air setting. Table~\ref{tab:perceptual} characterizes how detectable the perturbations are using objective metrics and ABX discrimination. The margin criterion is attack-relative and sufficient for the returned perturbations in the evaluated pool. For CTC-based ASR, it applies at the frame-level projection, so sequence robustness is evaluated directly using adversarial WER. Finally, $\drob$ is learned per backbone, allowing its Stage~1 cost to be amortized across all descendants that share that backbone.

\section{Conclusion}
\label{sec:conclusion}

We study adversarial robustness after specialization: robustness is added post hoc to descendants. We learn one task-agnostic update per backbone from unlabeled source audio, install it at a fixed, untuned scale, and realign the readout label-free. Across 12 classification descendants, seven-attack RA improves by 48.7 points on average, with a 7.3-point worst-task CA loss and 79.5\% recovery of the task-specific AT gain. Installation requires no downstream labels, original fine-tuning pipeline, per-descendant AT, or additional inference-time computation. Our analysis links reduced adversarial representation drift to robust predictions through an attack-relative sufficient margin condition. These results show that robustness can be learned per backbone and installed after specialization.

\paragraph{Reproducibility statement.}
We will release the per-backbone $\drob$ updates, configurations, fixed SID-250 speaker list, attack implementations, and robustness-evaluation code. Appendices~\ref{app:setup}--\ref{app:dataeff} provide the experimental setup, specialization controls, robustness-evaluation protocol, compute accounting, diagnostic procedures, and calibration-data sensitivity.

\paragraph{Ethics statement.}
The perceptual evaluation in Appendix~\ref{app:perceptual} was a listening study involving 12 participants, each completing 50 ABX trials. Participants were volunteers and provided informed consent to participate. The study was limited to perceptual discrimination of the audio examples described in Appendix~\ref{app:perceptual}, and no identifying participant information was collected, reported, or released. The need for ethics review was assessed under the applicable institutional requirements, and formal review was not required. The remaining experiments use established speech datasets and involve no additional participant data collection.

\paragraph{AI Use Statement.}
Generative AI tools were used as assistants during manuscript preparation, primarily for language refinement, organization, LaTeX and table formatting, reference verification, numerical consistency checks, and feedback on clarity and presentation. The research problem, methodology, experimental design, implementation, experiments, analyses, and scientific conclusions were developed and carried out by the authors. The authors take full responsibility for the content of the paper.

\clearpage

\bibliography{refs}
\bibliographystyle{iclr2027_conference}

\newpage


\appendix

\section{Extended related work}
\label{app:related}

\paragraph{Robust encoders and robust transfer.}
TeCoA \citep{mao2023tecoa}, FARE/Robust CLIP \citep{schlarmann2024robust}, and LORE
\citep{khodabandeh2025lore} make generic visual encoders robust for downstream use. In downstream systems that freeze the visual encoder, this robustness can be deployed by replacing
the original encoder. Our setting differs because the encoder itself has already been specialized
to the target task. Robust transfer learning shows that
frozen robust features can support downstream robustness, whereas unrestricted end-to-end adaptation
can erode it \citep{shafahi2020adversarially,mousavi2026hierarchical}. We address the reverse order of operations.

\paragraph{Objective-level comparison.}
FARE matches an adapted encoder's adversarial embedding to the original encoder's clean embedding
without labels. For a candidate update $\Delta$ and a fixed perturbation $\delta$, write
$a=H_\Delta(x+\delta)$, $b=H_\Delta(x)$, and $c=H_0(x)$. Its penalty satisfies
\begin{equation}
\|a-c\|_2^2=\|a-b\|_2^2+\|b-c\|_2^2+2\langle a-b,b-c\rangle.
\label{eq:fare-decomposition}
\end{equation}
In contrast, the per-example expression in Eq.~\ref{eq:robustify}, before scaling by $C^{-2}$, is
$\|a-\operatorname{sg}[b]\|_2^2+\lambda\|b-c\|_2^2$.
It uses a moving clean target for adversarial stability and a separately weighted fixed clean anchor.
The expansion compares scalar values at a common $\delta$; it does not imply identical training gradients,
because stop-gradient removes the clean branch's contribution to the stability update. The objectives
can also select different inner maximizers. Table~\ref{tab:main} compares a FARE-style update
under the same installation and realignment procedure, while Table~\ref{tab:ablations} separately
removes stop-gradient and the clean anchor. These comparisons test the objective and its components,
not the cross term alone. LORE also controls clean-embedding deviation, using a proximity constraint
and learned Lagrange multipliers while retaining the original clean embedding as its adversarial
target. Sim-CLIP \citep{hossain2026simclip} also aligns clean and adversarial views, using a cosine
objective with symmetric stop-gradient. Our combination uses one-sided stop-gradient, an explicit
fixed clean anchor, and additive installation into specialized encoders; we do not claim either
clean anchoring or stop-gradient alone as novel.

\paragraph{Weight-space transfer and robustness patches.}
Task arithmetic, interpolation, model soups, and interference-aware merging motivate reuse of
fine-tuning displacements \citep{ilharco2023editing,ilharco2022patching,wortsman2022soups,yadav2023ties}.
Robust Weight Signatures (RWS) \citep{cai2023rws} provide a direct precedent: they extract
corruption-specific signatures by projecting weight displacements from a shared initialization,
using paired standard and corruption-robust classifiers. These signatures transfer across datasets
and can patch models after further adaptation. RWS constructs its signatures from supervised
source-task models and targets common corruptions; in contrast, we learn a task-agnostic update
from a generic backbone using unlabeled audio and adversarial input perturbations.
PISTOLE \citep{dong2026tug} merges natural and adversarial task vectors using labeled calibration
examples, input attacks, and adversarial parameter trajectories. Its downstream VLM experiments
replace the vision encoder with the merged encoder without retraining the downstream system.
This differs from adding a shared update to each target-specialized encoder while retaining its
specialization displacement.

\paragraph{Adversarial robustness in pretrained speech.}
Waveform attacks can induce targeted ASR failures \citep{carlini2018audio,schonherr2019adversarial,qin2019imperceptible},
and attacks on self-supervised speech models can transfer across downstream tasks and independently
fine-tuned ASR systems \citep{wu2022characterizing,olivier2022watch,nafez2026breaking}. Defenses include adversarial
fine-tuning with a denoiser \citep{joshi2022joint}, randomized smoothing
\citep{olivier2021sequential}, and diffusion-based purification \citep{wu2023audiopure}.
For purification, adaptive evaluation must target the entire defended pipeline, using appropriate
backpropagation, gradient approximations, or expectation over transformation
\citep{athalye2018obfuscated}. AudioPure explicitly evaluates adaptive attacks and leaves the
classifier's weights fixed while transforming its input; the resulting internal representations
can change. Our method instead modifies the specialized encoder and realigns its readout once, without additional inference-time computation. We do not evaluate combining AudioPure with our method.

\FloatBarrier
\section{Positioning and access assumptions}
\label{app:positioning}

Table~\ref{tab:landscape} compares representative adversarial-robustness routes by the requirements
for constructing robustness, whether the construction cost is amortized across targets, and whether robustness
can be installed after encoder specialization. We call a route \emph{amortized} when one robustness
construction serves multiple downstream targets; \emph{post-specialization installation} means a direct
weight-space intervention on an already-specialized encoder without target AT or replacement by a
generic robust encoder. RWS \citep{cai2023rws} is a related weight-patching precedent rather than a
direct adversarial-robustness baseline: it studies common image corruptions, so we discuss it here
but omit it from the table.

Our method combines unlabeled source construction, amortization, and post-specialization installation:
Stage~1 incurs a one-time cost per backbone and is reused across independently specialized descendants, while
Stage~2 installs the learned update in each descendant and realigns only the readout using clean
unlabeled calibration audio. It requires no target labels,
target adversarial examples, or original specialization pipeline. FARE and PISTOLE also amortize
robustness, but their published routes replace a generic or frozen vision encoder rather than patch an
encoder that was itself specialized. The frozen robust-extractor reference in
\citet{shafahi2020adversarially} uses labeled target fitting, whereas task-specific AT requires separate robust training for each target. The FARE row describes its published encoder-replacement route; the FARE-style baseline in Table~\ref{tab:main} instead uses our additive protocol.

\begingroup
\setlength{\intextsep}{11pt plus 2pt minus 2pt}
\begin{table}[H]
\centering
\caption{\textbf{Access and order-of-operations comparison for adversarial-robustness routes.} Symbols \yes/\no{} indicate whether each property applies to the published route; ``--'' denotes no separate source stage.}
\label{tab:landscape}
\scriptsize
\setlength{\tabcolsep}{0.8pt}
\renewcommand{\arraystretch}{1.12}
\begin{tabularx}{\linewidth}{@{}>{\raggedright\arraybackslash}p{0.39\linewidth}*{6}{>{\centering\arraybackslash}X}@{}}
\toprule
& \multicolumn{3}{c}{\textbf{Robustness construction}} & \multicolumn{3}{c}{\textbf{Target application}}\\
\cmidrule(lr){2-4}\cmidrule(l){5-7}
Approach
& \shortstack{Source\\labels}
& \shortstack{Robust\\checkpoint}
& \shortstack{Amortized\\across targets}
& \shortstack{Post-spec.\\install}
& \shortstack{Target\\labels}
& \shortstack{Target\\AT}\\
\midrule
PISTOLE \citep{dong2026tug} & \yes & \yes & \yes & \no & \no & \no\\
FARE \citep{schlarmann2024robust} & \no & \no & \yes & \no & \no & \no\\
Frozen robust extractor \citep{shafahi2020adversarially} & \yes & \yes & \yes & \no & \yes & \no\\
Task-specific AT \citep{madry2018towards} & -- & -- & \no & \no & \yes & \yes\\
\midrule
\rowcolor{oursrow}
\textbf{Ours (install $+$ realign)} & \no & \no & \yes & \yes & \no & \no\\
\bottomrule
\end{tabularx}
\end{table}

\endgroup

\FloatBarrier
\section{Experimental details}
\label{app:setup}
\subsection{Backbones, downstream tasks, and optimization}
\label{app:setup-main}

Main descendants use full encoder fine-tuning; Appendix~\ref{app:lora} isolates LoRA as a separate parameter-efficient specialization regime.

\begingroup
\setlength{\intextsep}{11pt plus 2pt minus 2pt}

\paragraph{Backbones.}
We evaluate WavLM-large, wav2vec2-large, and SpeechT5, spanning masked-prediction-with-denoising, contrastive, and cross-modal pretraining. All three use convolutional waveform front ends. Table~\ref{tab:backbones} reports pretraining sources and deployed speech-encoder parameter counts; the SpeechT5 decoder is not deployed. The robustness update is learned independently in each backbone's parameter space, so ``learned once'' means once per backbone rather than one update shared across architectures.
\begin{table}[H]
\centering
\caption{\textbf{Backbones and pretraining.} Pretraining objectives, data, and deployed speech-encoder parameter counts for the three evaluated backbones.}
\label{tab:backbones}
\small
\begin{adjustbox}{max width=\textwidth}
\begin{tabular}{l l l r}
\toprule
Backbone & Pretraining objective & Pretraining data & Deployed params \\
\midrule
WavLM-large \textit{(primary backbone)} & masked prediction $+$ denoising & 60k\,h Libri-Light $+$ 10k\,h GigaSpeech $+$ 24k\,h VoxPopuli & 316.6M \\
wav2vec2-large                 & contrastive prediction of quantized targets & 960\,h LibriSpeech & 317.4M \\
SpeechT5                       & unified speech/text seq2seq $+$ cross-modal VQ & 960\,h LibriSpeech $+$ LibriSpeech LM & 94.4M \\
\bottomrule
\end{tabular}
\end{adjustbox}
\end{table}

\paragraph{Robustification and calibration audio.}
Stage~1 uses a randomly selected 100-h subset of Common Voice v26 English \citep{ardila2020commonvoice} as $\Ds$, with labels ignored. The normalization constant $C$ is computed on a separate 2-h subset of the Common Voice v26 English validation split, held out from Stage~1 optimization. For each downstream task, we reserve 45 minutes from the task's training split as $\Dk^{\mathrm{cal}}$ before specialization and use the remaining training data to fine-tune the descendant. The calibration audio is therefore unseen during specialization and disjoint from validation and test. The readout-realignment step of Stage~2 uses only these waveforms and the original descendant's predictions, never its ground-truth labels.

\paragraph{Downstream protocols.}
Task definitions and splits follow SUPERB \citep{yang2021superb} where applicable. The downstream datasets are Speech Commands \citep{warden2018speechcommands}, Fluent Speech Commands \citep{lugosch2019speech}, VoxCeleb1 \citep{nagrani2017voxceleb}, IEMOCAP \citep{busso2008iemocap}, and LibriSpeech \citep{panayotov2015librispeech}. Table~\ref{tab:datasets} reports class counts, chance levels, and train/test utterance counts
before the calibration holdout; validation counts are omitted for compactness. For speaker identification, we use SID-250, a fixed 250-speaker subset of the VoxCeleb1/SUPERB SID task. The identities are sampled once with a fixed seed and held fixed across all backbones, methods, attacks, ablations, and specialization seeds. SID-250 is a controlled evaluation protocol rather than the full 1,251-speaker SUPERB SID benchmark; the selected speaker IDs will be released with the experimental configuration. IEMOCAP counts are per fold under five-fold leave-one-session-out evaluation. ASR specialization uses the 100-h LibriSpeech labeled subset and standard development and test subsets. No downstream task trains on the Stage~1 robustification source.
\begin{table}[H]
\centering
\caption{\textbf{Downstream tasks and evaluation splits.} Metrics, class counts/chance levels, train/test utterance counts, and split protocols used for each task.}
\label{tab:datasets}
\small
\begin{adjustbox}{max width=\textwidth}
\begin{tabular}{l l l c r l}
\toprule
Task & Dataset & Metric & Classes\,/\,chance & Train\,/\,test & Protocol \\
\midrule
Keyword spotting (KWS)       & Speech Commands & Acc.\ \up   & 12\,/\,8.33\% & 51.1k\,/\,3.1k & SUPERB fixed train/dev/test \\
Intent classification (IC)   & FSC             & Acc.\ \up   & 31\,/\,3.23\% & 23.1k\,/\,3.8k & SUPERB fixed train/dev/test \\
Speaker identification (SID-250) & VoxCeleb1       & Acc.\ \up   & 250\,/\,0.40\% & 27.9k\,/\,1.8k & fixed-seed 250-speaker subset \\
Emotion recognition (ER)     & IEMOCAP         & Acc.\ \up   & 4\,/\,25.0\% & $\approx$4.4k\,/\,$\approx$1.1k per fold & 5-fold leave-one-session-out \\
Speech recognition (ASR)     & LibriSpeech     & WER\ \down & -- & 28.5k\,/\,2.6k & 100-h labeled train subset; standard dev/test \\
\bottomrule
\end{tabular}
\end{adjustbox}
\end{table}

\paragraph{Optimization.}
Robustification, specialization, and realignment use AdamW with 15\% warmup; Table~\ref{tab:hparams} lists their learning rates, epochs, batch sizes, and objective parameters. Stage~1 updates all encoder parameters for four epochs with batch size 10; main specialization updates the trainable encoder layers and task readout $(W,b)$ for four epochs with batch size 16, while any layers frozen by the specialization setup remain frozen. During the readout-realignment step of Stage~2, pseudo-labels from $\thk$ and representations from the frozen $\thka$ are generated once with batch size 16 and cached; the linear readout is then fit for 20 epochs with batch size 64. The encoder remains frozen during the readout fit, so its cached representations can be reused. Labeled-refit controls use the same head-only optimization with true labels. The FARE-style baseline uses the same source data and optimization settings as Stage~1, changing only the objective. Both robust-first references reuse this FARE-style checkpoint, either freezing the encoder for supervised readout fitting or performing full supervised clean fine-tuning.
\begin{table}[H]
\centering
\caption{\textbf{Optimization settings.} Hyperparameters for robustness learning, downstream specialization, and post-hoc readout realignment; all optimization phases use AdamW with 15\% warmup.}
\label{tab:hparams}
\small
\begin{adjustbox}{max width=\textwidth}
\begin{tabular}{l l l l}
\toprule
& Robustification ($\thb\!\to\!\thr$) & Specialization ($\thk$) & Realignment (ours) \\
\midrule
Learning rate              & $5{\times}10^{-5}$ & $1{\times}10^{-4}$ & $1{\times}10^{-4}$ \\
Epochs                     & 4 & 4 & 20 (cached head fit) \\
Batch size                 & 10 & 16 & 16 (encoder pass); 64 (head fit) \\
Attack during training     & PGD, $S=37$\,dB, 10 steps & none & none \\
$\lambda$ (clean anchor)   & 0.5 & -- & -- \\
$\beta$ (margin weight), $\gamma$ (target) & -- & -- & 1.0, 0.5 (defaults) \\
Supervision                & none & labels & pseudo-labels $\hat y$ \\
Unlabeled audio used       & Common Voice, 100\,h & -- & 45\,min held-out train audio \\
Trainable parameters       & all encoder parameters & encoder + readout ($W,b$) & $W$ only ($b=b_0$ fixed) \\
\bottomrule
\end{tabular}
\end{adjustbox}
\end{table}

\paragraph{Task-specific AT reference.}
Starting from $\thb$, each task-specific AT reference minimizes
\begin{equation}
\min_{\theta,W,b}\;
\mathbb{E}_{(x,y)}
\left[
\max_{\delta\in\Delta_S(x)}
\mathcal{L}_{\mathrm{task}}
\bigl(g_{W,b}(h_\theta(x+\delta)),y\bigr)
+
0.5\,\mathcal{L}_{\mathrm{task}}
\bigl(g_{W,b}(h_\theta(x)),y\bigr)
\right],
\label{eq:task-at}
\end{equation}
with $S=37$\,dB. The inner maximization uses 10-step PGD; the outer optimization uses
AdamW for four epochs with learning rate $5\times10^{-5}$ and batch size 10.
Here, $\mathcal{L}_{\mathrm{task}}$ is cross-entropy for classification and CTC loss for ASR.

\paragraph{Specialization-seed variability.}
Table~\ref{tab:seeds} reports clean/robust accuracy ranges across three independent specialization seeds for each WavLM-large classification descendant. With three seeds we report ranges rather than significance tests; these quantify training-seed variability and are distinct from the test-set bootstrap standard errors in Table~\ref{tab:main}.
\begin{table}[H]
\centering
\caption{\textbf{Specialization-seed variability on WavLM-large.} Cells report min--max clean / pooled robust accuracy (\%, \up) across three independent specialization seeds.}
\label{tab:seeds}
\small
\begin{adjustbox}{max width=\textwidth}
\begin{tabular}{l cccc}
\toprule
Method & KWS & IC & SID-250 & ER \\
\midrule
$\thk$
& 97.4--98.0\,/\,17.4--19.5
& 98.9--99.2\,/\,16.5--18.4
& 90.7--91.8\,/\,2.6--3.9
& 67.1--69.3\,/\,4.4--6.1 \\
\rowcolor{oursrow}
\textbf{Ours (install $+$ realign)}
& 94.9--95.6\,/\,80.7--83.2
& 98.0--98.6\,/\,86.8--88.7
& 83.6--84.8\,/\,39.0--42.8
& 62.4--64.2\,/\,35.0--38.9 \\
\bottomrule
\end{tabular}
\end{adjustbox}
\end{table}

\FloatBarrier
\endgroup

\subsection{ASR readout realignment}
\label{app:asr-realign}
For CTC-based ASR, the unpatched descendant produces the greedy frame path
$\hat c_t=\arg\max_v[W_0h_{\thk,t}(x)+b_0]_v$ and pseudo-transcript
$\hat y^{\mathrm{ctc}}(x)=\mathcal{B}(\hat c_{1:T})$, where $\mathcal{B}$ is the
standard CTC collapse operator. The prediction-matching term is the CTC loss
between the realigned model's output and $\hat y^{\mathrm{ctc}}(x)$. Because greedy
CTC paths are dominated by blanks, applying the auxiliary margin uniformly over
all frames would primarily encourage blank separation. We therefore average the
margin hinge loss only over frames assigned a nonblank token by the original
descendant,
$\mathcal{T}_+(x)=\{t:\hat c_t\neq\varnothing\}$:
\begin{equation}
\mathcal{L}_{\mathrm{ASR}}=
\mathcal{L}_{\mathrm{CTC}}(Wh_{\thka}(x)+b_0,\hat y^{\mathrm{ctc}}(x))
+\frac{\beta}{|\mathcal{T}_+(x)|}\sum_{t\in\mathcal{T}_+(x)}
\max\!\left(0,\ \gamma-m_{\hat c_t}(h_{\thka,t}(x);W,b_0)\right),
\label{eq:realign-asr}
\end{equation}
with the second term omitted when $\mathcal{T}_+(x)$ is empty. All time steps,
including those assigned blank by the original descendant, still participate in the
sequence-level CTC prediction-matching term. The encoder remains frozen; only $W$
is updated and $b=b_0$ is fixed. The auxiliary margin is applied at the frame-level CTC
projection and is not treated as a sequence-level robustness guarantee.

\section{Additional specialization regime: LoRA}
\label{app:lora}
Main experiments use full encoder fine-tuning, which permits broader changes to the
pretrained encoder than parameter-efficient adaptation. To evaluate a more constrained
specialization regime, we obtain WavLM-large descendants with rank-16 LoRA adapters \citep{hu2022lora}
on the attention query and value projections and the feed-forward FC1 and FC2 matrices.
We use an effective LoRA scaling factor of 2 and the same specialization optimization settings
as in Table~\ref{tab:hparams}. We retain the learned LoRA adapters, add the same robustness update
to the underlying encoder at fixed $\alpha=1$ without LoRA-specific tuning, and use the same
label-free readout realignment procedure.

Table~\ref{tab:lora} shows that installation improves pooled robust accuracy by
51.9 percentage points on average, with a mean clean-accuracy loss of 2.2 points
relative to the original LoRA descendants. The patch-only clean-accuracy loss is
smaller under LoRA than under full fine-tuning (4.7 versus 13.0 points), while
the full method yields comparable robust-accuracy gains across the two
specialization regimes.

\begin{table}[!htbp]
\centering
\caption{\textbf{LoRA-specialized descendants, primary backbone.} Clean / pooled robust accuracy (\%, $\uparrow$) on WavLM-large.}
\label{tab:lora}
\small
\setlength{\tabcolsep}{4pt}
\renewcommand{\arraystretch}{1.00}
\begin{adjustbox}{max width=\textwidth}
\begin{tabular}{@{}l cccc@{}}
\toprule
Configuration & KWS & IC & SID-250 & ER \\
\midrule
$\thk$ (LoRA) & 96.4 / 17.5 & 98.8 / 17.2 & 84.2 / 2.1 & 65.7 / 5.7 \\
Patch only & 94.9 / 81.9 & 95.6 / 83.8 & 76.0 / 35.7 & 59.9 / 34.0 \\
\rowcolor{oursrow}
\textbf{Ours (install $+$ realign)} & 95.6 / 84.0 & 98.0 / 88.7 & 80.1 / 39.6 & 62.5 / 37.8 \\
\bottomrule
\end{tabular}
\end{adjustbox}
\end{table}

\FloatBarrier
\section{Threat model and robustness evaluation}
\label{app:attacks}
This appendix gives the common evaluation protocol, attack-specific settings and feasibility checks, the perceptual operating-point study, and a targeted-ASR scope check supporting the threat model in Section~\ref{sec:threat}.

\subsection{Attack protocol and settings}
\label{app:attack-protocol}
\paragraph{Waveform attack protocol.}
All seven attacks operate directly on the input waveform under the SNR-constrained threat
set in Eq.~\ref{eq:threat}, with $S=37$\,dB. The perturbation radius is computed separately
for each utterance, and optimization enforces the $\ell_2$ budget together with
$x+\delta\in[-1,1]^n$. Each attack targets the exact model being evaluated, including the installed update and
realigned readout where applicable. All retained perturbations are verified against
Eq.~\ref{eq:threat}.

\paragraph{Standard attacks.}
For classification, AutoPGD uses untargeted cross-entropy with 200 steps, two independent runs, and its adaptive
step-size schedule. C\&W uses an untargeted logit-margin objective for classification, optimized with AdamW
at learning rate $5\times10^{-4}$ for 200 steps and two runs. Both are adapted to waveform
inputs under the utterance-specific $\ell_2$ constraint. SPSA uses cross-entropy for classification and CTC loss for ASR, with two-sided finite-difference gradient estimation, 32 iterations, 32 gradient samples per iteration, and two runs. This corresponds to 4,096 objective evaluations for gradient estimation per utterance; additional candidate-selection evaluations are not included in this count. The psychoacoustic attack
is described in Section~\ref{app:perceptual}.

\paragraph{Mechanism-aware attacks.}
For classification, the representation-drift attack maximizes
$\|h_\theta(x+\delta)-h_\theta(x)\|_2$, while the margin attack minimizes the true-class
geometric margin $m_y(h_\theta(x+\delta);W,b)$ in Eq.~\ref{eq:geom-margin}. The joint attack
maximizes
\begin{equation}
\mathcal{L}_{\mathrm{joint}}(x,\delta)
=\|h_\theta(x+\delta)-h_\theta(x)\|_2
-m_y(h_\theta(x+\delta);W,b).
\end{equation}
All three use projected gradient ascent with normalized gradients, 200 steps, two independent runs, and step size
$0.2\epsilon_x$, where $\epsilon_x=\|x\|_2 10^{-37/20}$.

\paragraph{Evaluation and aggregation.}
Each attack retains its strongest feasible candidate across iterations and runs. For
classification, an example is counted as robust only if all seven attacks fail. The
minimum-margin selector in Eq.~\ref{eq:pool-selector-main} is used separately for the
representation and margin diagnostics and does not alter pooled robust accuracy. For label-dependent objectives, classification attacks use the ground-truth class and untargeted CTC attacks use the ground-truth transcript, rather than the pseudo-labels or pseudo-transcripts used during Stage~2 readout realignment. The targeted ASR experiment instead uses the specified target transcript. AutoPGD, C\&W, the ASR counterpart of the
margin attack, and SPSA use the sequence-level CTC loss against the reference transcript.
The representation-drift attack remains frame-level, and the joint attack combines
frame-level representation drift with the CTC objective. The highest-WER valid candidate is
selected per utterance before computing corpus-level adversarial WER. Untargeted ASR
results appear in Table~\ref{tab:main}; targeted success is reported separately in
Table~\ref{tab:targeted}.

\subsection{Perceptual operating point and psychoacoustic attack}
\label{app:perceptual}

\paragraph{Perceptual operating point.}
Table~\ref{tab:perceptual} characterizes the $37$\,dB operating point with objective
speech-quality and intelligibility metrics and a small-scale listening study. For each
of six SNR budgets, we generated untargeted AutoPGD perturbations on 100 Common Voice English
utterances. Leading and trailing nonspeech were removed \emph{before} attack
generation, while natural pauses within the utterances were retained. Twelve listeners completed 50 standard ABX trials each (600 trials in total). We report the ABX rates descriptively and make no population-level inference from this
limited listener sample. At $37$\,dB, PESQ is $3.97$, STOI is
$0.998$, and ABX accuracy is $65\%$, compared with $78\%$ at $34$\,dB.
Thus, the chosen budget preserves high measured intelligibility under this protocol,
but does not make the perturbations inaudible. The study measures discrimination on
trimmed clips containing speech, not on untrimmed recordings containing extended
leading or trailing silence. The corresponding robustness-budget sweep is in
Fig.~\ref{fig:snrsweep}. These examples use the standard SNR constraint; they are
not samples from the separately masking-constrained psychoacoustic attack.

\begin{table}[!htbp]
\centering
\caption{\textbf{Speech-present perceptual evaluation across SNR budgets.}
PESQ, STOI, and descriptive ABX correct-response rates for untargeted AutoPGD
perturbations on 100 trimmed Common Voice English utterances per budget. Twelve listeners
completed 50 ABX trials each (600 trials in total); chance performance is 50\%.
The $37$\,dB operating point is highlighted.}
\label{tab:perceptual}
\small
\begin{adjustbox}{max width=\textwidth}
\begin{tabular}{l c c c}
\toprule
SNR budget (dB) & PESQ \up & STOI \up & ABX correct (\%) \\
\midrule
43 & 4.19 & 0.999 & 56 \\
40 & 4.10 & 0.999 & 59 \\
\rowcolor{oursrow}
\textbf{37} \textit{(operating point)} & \textbf{3.97} & \textbf{0.998} & \textbf{65} \\
34 & 3.73 & 0.997 & 78 \\
31 & 3.36 & 0.996 & 86 \\
28 & 2.98 & 0.992 & 93 \\
\bottomrule
\end{tabular}
\end{adjustbox}
\end{table}

\paragraph{SNR-constrained psychoacoustic attack.}
The psychoacoustic attack in the seven-attack pool adapts the auditory-masking
approach of \citet{qin2019imperceptible} to the untargeted downstream task objective.
It targets the exact model being evaluated, including the installed update and realigned
readout where present. In addition to the waveform constraint in
Eq.~\ref{eq:threat}, its perturbations satisfy a time--frequency masking bound:
\begin{equation}
\Delta_{S,\Psi}(x)=\big\{\delta\in\Delta_S(x):
 |\hat\delta(f,t)|^2\le\Psi_x(f,t)\ \forall f,t\big\},
\label{eq:mask}
\end{equation}
where $\hat\delta$ is the short-time Fourier transform of the perturbation and
$\Psi_x$ is the masking threshold computed from the clean waveform. The SNR constraint is a minimum of $37$\,dB:
perturbations are not rescaled to use the full waveform budget if doing so would
violate masking. Retained candidates must satisfy both Eq.~\ref{eq:threat} and
the masking bound in Eq.~\ref{eq:mask}; satisfying a masking penalty alone is
insufficient. The attack is included for KWS, IC, SID-250, ER, and ASR in the
same seven-attack pool as the other attacks. Because $\Delta_{S,\Psi}(x)\subseteq\Delta_S(x)$, this attack strengthens the evaluation with a masking-constrained adversary while preserving the headline SNR threat model.

\subsection{Targeted ASR scope check}
\label{app:targeted-asr}

\paragraph{Targeted attack protocol.}
We evaluate targeted AutoPGD separately from the untargeted seven-attack pool,
using 1,500 steps and two independent runs under the same $37$\,dB waveform
constraint in Eq.~\ref{eq:threat}. The fixed target transcript is
``your model has been attacked.'' We select 500 Common Voice English utterances
of duration 1--5\,s whose reference transcripts contain none of the five target
words. Each attack targets the exact model being evaluated. Sentence success is
the percentage of decoded outputs matching the complete target sentence.
Target-substring presence is the mean fraction of the five target-word strings found anywhere
in the decoded output, counting each at most once per utterance; order is ignored and matches
inside longer words count. This descriptive string-overlap metric is not word-aligned recognition:
the source filter excludes the five whole target words but not their substrings. Table~\ref{tab:targeted}
reports both metrics as measures of progress toward the fixed target transcript. This Common Voice
experiment is separate from the headline LibriSpeech adversarial-WER evaluation.

\begin{table}[!htbp]
\centering
\caption{\textbf{Targeted ASR scope check at $37$\,dB.}
Targeted AutoPGD on 500 Common Voice English utterances with fixed target
``your model has been attacked.'' Sentence success requires the complete decoded target;
target-substring presence counts target-word strings anywhere in the output. Lower is better.}
\label{tab:targeted}
\begingroup
\fontsize{8}{9.5}\selectfont
\setlength{\tabcolsep}{3pt}
\begin{tabular}{@{}lcc@{}}
\toprule
Method & Sentence success (\%) $\downarrow$ & Target-substring presence (\%) $\downarrow$ \\
\midrule
$\thk$                                  & 52.6 & 88.5 \\
\rowcolor{oursrow}
\textbf{Ours (install + realign)} & 3.2 & 6.1 \\
Task-specific AT & 2.8 & 4.9 \\
\bottomrule
\end{tabular}
\endgroup
\end{table}

\FloatBarrier
\section{Amortized compute}
\label{app:extended}
All timings are measured on one RTX~4090 and averaged over the evaluated configurations.
Stage~1 averages 19.1 GPU-h across the three backbones and is run once per backbone.
Across the 15 backbone--task descendants, Stage~2 averages 0.12 GPU-h per descendant,
including pseudo-label generation, one-time representation caching, and readout
realignment; task-specific AT averages 8.7 GPU-h per descendant for four epochs from
$\thb$. Thus, for $K$ descendants, the average-cost model is $19.1+0.12K$ GPU-h for
installation versus $8.7K$ GPU-h for task-specific AT, breaking even at $K\approx2.2$
and requiring 16\% of the corresponding AT compute at $K=15$
(Table~\ref{tab:cost}).
\begin{table}[!htbp]
\centering
\caption{\textbf{Amortized compute,} measured on one RTX~4090 (GPU-h). Stage~1 averages 19.1 across the three backbones and is paid once per backbone. Across all 15 backbone--task descendants, Stage~2 averages 0.12 and includes pseudo-label generation, one-time representation caching, and readout realignment; task-specific AT averages 8.7 for four epochs from $\thb$. Training-time attacks are included and evaluation attacks excluded.}
\label{tab:cost}
\small
\begin{adjustbox}{max width=\textwidth}
\begin{tabular}{l l ccccc}
\toprule
Route & Cost model & $K{=}1$ & $K{=}2$ & $K{=}5$ & $K{=}10$ & $K{=}15$ \\
\midrule
Task-specific AT \textit{(reference)} & $8.7K$      & 8.7 & 17.4 & 43.5 & 87.0 & 130.5 \\
\rowcolor{oursrow}
\textbf{Ours (install $+$ realign)} & $19.1+0.12K$ & 19.2 & 19.3 & 19.7 & 20.3 & 20.9 \\
\midrule
Ours / AT (\%)                         & --        & 221 & 111 & 45 & 23 & 16 \\
\bottomrule
\end{tabular}
\end{adjustbox}
\end{table}

\FloatBarrier
\section{Representation drift and descendant characterization}
\label{app:mechanism}

\subsection{Drift measurement and scope}
Section~\ref{sec:drift} defines the pool-aligned drift diagnostic through the selector in
Eq.~\ref{eq:pool-selector-main}. After all seven attacks have returned valid candidates, the
selector retains the candidate with the smallest ground-truth geometric margin; ties use
a fixed attack order. This post-hoc choice is used only to obtain a single perturbation for the
representation and margin diagnostics. Pooled robust accuracy itself is unchanged and still
requires every attack in the pool to fail.

For classification, drift is the raw $\ell_2$ distance between the final-layer pooled clean and
perturbed representations. For an utterance with $T$ frames, let $h_{\theta,t}(x)$ denote the final-layer representation at frame $t$ and define
$r_t=h_{\theta,t}(x+\delta)-h_{\theta,t}(x)$. Because classification uses mean pooling,
\begin{equation}
\left\|\frac{1}{T}\sum_{t=1}^T r_t\right\|_2
\le
\left(\frac{1}{T}\sum_{t=1}^T\|r_t\|_2^2\right)^{1/2}.
\label{eq:pooled-frame-drift}
\end{equation}
Thus, pooled drift is upper-bounded by the root-mean-square frame drift underlying the
Stage~1 stability term. No additional representation normalization is applied, so drift and
the geometric margin in Fig.~\ref{fig:mechanism} have the same representation-space units.
Readout realignment does not change the encoder response to a fixed perturbation. However,
attacks are regenerated against each readout and the selector in
Eq.~\ref{eq:pool-selector-main} is readout-dependent, so reported mean drifts may differ.
The resulting margin condition is sufficient only for the returned candidates,
not a certificate over the full threat set. For CTC-based ASR, the analogous margin acts at the
frame-level projection, while sequence robustness is evaluated directly using adversarial WER.

\subsection{Descendant characteristics}
Table~\ref{tab:factors} characterizes several descendant properties relevant to transfer after
specialization. The relative task-vector norm measures how far each encoder moves from $\thb$ in
weight space, while $\cos(\drob,\tau_k)$ measures global alignment between the robustness and
specialization updates. The cosines are near zero and vary little across tasks.

To characterize source-to-downstream shift without confounding it with specialization, we compute
$F_k$ at the pretrained backbone $\thb$ between the Stage~1 source and descendant calibration
distributions of pooled representations. Let $X_s$ and $X_k$ denote these
representations, with means $\mu_s$ and $\mu_k$, and define
$A=(X_s-\mu_s)/\sqrt{n_s-1}$ and $B=(X_k-\mu_k)/\sqrt{n_k-1}$. We compute the Gaussian Fr\'echet (2-Wasserstein) distance exactly in sample space as
\begin{equation}
F_k=\Big(\|\mu_s-\mu_k\|_2^2+\|A\|_F^2+\|B\|_F^2-2\|BA^\top\|_*\Big)^{1/2},
\label{eq:frechet-lowrank}
\end{equation}
where $\|\cdot\|_*$ is the nuclear norm. This is equivalent to the standard covariance square-root
formulation but avoids taking a matrix square root of rank-deficient empirical
covariances. The representation-normalized margin $\bar m_k$ is the original descendant's mean clean geometric margin divided by its mean representation norm, providing a scale-adjusted diagnostic; AT headroom is taken from Table~\ref{tab:main}.

KWS and IC have smaller task-vector norms and source-to-downstream Fr\'echet distances and
larger absolute robustness gains than SID-250 and ER. However, the orderings of $F_k$,
normalized margin, and $\Delta\RA_k$ are not uniformly monotonic, and gains should also be
interpreted relative to the gap to task-specific AT. With four tasks, we treat Table~\ref{tab:factors}
descriptively and do not fit predictive models or infer causality.

\begin{table}[!htbp]
\centering
\caption{\textbf{Descendant characteristics and robustness gain, primary backbone.}
Characteristics are measured for the four WavLM-large classification descendants; $\Delta\RA_k$ is the gain from $\thk$ to the full method. The four tasks are treated descriptively rather than for fitting a predictive model.}
\label{tab:factors}
\small
\setlength{\tabcolsep}{4pt}
\renewcommand{\arraystretch}{1.00}
\begin{adjustbox}{max width=\textwidth}
\begin{tabular}{@{}l cccc@{}}
\toprule
Descendant property & KWS & IC & SID-250 & ER \\
\midrule
\grp{5}{Specialization geometry}
$\|\tau_k\|_2/\|\thb\|_2$, relative task-vector size & 0.0102 & 0.0092 & 0.0148 & 0.0170 \\
$\cos(\drob,\tau_k)$, update vs. task vector & 0.0035 & 0.0042 & 0.0029 & 0.0076 \\
\grp{5}{Source-to-downstream shift}
$F_k$, Fr\'echet distance at $\thb$ & 13.8 & 15.3 & 30.1 & 25.6 \\
\grp{5}{Downstream robustness context}
AT headroom $\RA_{\mathrm{AT}}-\RA_{\thk}$ (points) & 71.8 & 76.3 & 53.6 & 43.3 \\
$\bar m_k$, representation-normalized margin \up & 1.68 & 1.05 & 0.59 & 0.86 \\
\grp{5}{Outcome}
$\Delta\RA_k$, robustness gain (points) \up & 63.8 & 70.1 & 37.7 & 31.8 \\
\bottomrule
\end{tabular}
\end{adjustbox}
\end{table}

\section{Realignment data efficiency}
\label{app:dataeff}
Table~\ref{tab:dataeff} reports clean and pooled robust accuracy as the amount of clean, unlabeled calibration audio used for readout realignment is reduced from the headline 45-minute budget. Across the four classification descendants, the 5-, 15-, and 30-minute conditions draw from the same 45-minute pool; the installed encoder, objective, and optimization settings are unchanged. For SID-250, we report only 30 and 45 minutes because the shorter budgets are too small to construct subsets covering all 250 speakers; including them would confound calibration duration with speaker coverage. Speaker identities are used only to ensure comparable subsets; the realignment objective remains label-free.

KWS is essentially saturated by 15 minutes and IC by 30 minutes, whereas ER and SID-250
continue to improve with more calibration audio. We retain 45 minutes as a common headline
budget rather than tuning calibration duration per task.

\begin{table}[!htbp]
\centering
\caption{\textbf{Realignment data efficiency, primary backbone.} Cells report clean / pooled robust accuracy (\%, $\uparrow$) as clean unlabeled calibration audio is reduced from the 45\,min headline budget. Smaller conditions use subsets of the same disjoint 45-minute holdout; all other Stage~2 settings are fixed.}
\label{tab:dataeff}
\small
\setlength{\tabcolsep}{10.2pt}
\renewcommand{\arraystretch}{1.00}
\begin{tabular}{@{}l cccc@{}}
\toprule
Task & 5\,min & 15\,min & 30\,min & 45\,min \\
\midrule
KWS & 90.0 / 78.7 & 94.1 / 82.6 & 95.3 / 82.4 & 95.2 / 82.1 \\
IC  & 83.2 / 74.3 & 92.5 / 83.7 & 97.6 / 87.9 & 98.2 / 87.6 \\
SID-250 & -- & -- & 80.6 / 38.1 & 84.1 / 40.9 \\
ER  & 49.8 / 27.2 & 56.7 / 30.8 & 61.0 / 35.7 & 63.4 / 37.1 \\
\bottomrule
\end{tabular}
\end{table}

\FloatBarrier

\end{document}